\pdfoutput=1
\documentclass[letterpaper]{article} % DO NOT CHANGE THIS
\usepackage[preprint]{aaai2027}  % DO NOT CHANGE THIS
\usepackage[hyphens]{url}  % DO NOT CHANGE THIS
\usepackage{graphicx} % DO NOT CHANGE THIS
\usepackage{natbib}  % DO NOT CHANGE THIS AND DO NOT ADD ANY OPTIONS TO IT
\usepackage{caption} % DO NOT CHANGE THIS AND DO NOT ADD ANY OPTIONS TO IT
\usepackage{amsmath}
\usepackage{amssymb}
\usepackage{booktabs}
\allowdisplaybreaks
\usepackage{multirow}
\usepackage{algorithm}
\usepackage{algorithmic}
\floatname{algorithm}{Report}
\newcommand{\cmark}{\checkmark}
\newcommand{\xmark}{\ensuremath{\times}}

\title{MetaWriter: Turning Survey Generation from an Opaque Pipeline into a Governable Process}
\author{
    Yue Xu\textsuperscript{\rm 1,\rm 2}\equalcontrib,
    Chenghang Li\textsuperscript{\rm 3}\equalcontrib,
    Yiming Zhang\textsuperscript{\rm 1,\rm 2},
    Zhanpeng Jin\textsuperscript{\rm 3},
    Chengzhang Yu\textsuperscript{\rm 3}\corresponding,
    Yanyan Chen\textsuperscript{\rm 1,\rm 2}\corresponding
}
\affiliations{
    \textsuperscript{\rm 1}Hefei Institutes of Physical Science, Chinese Academy of Sciences, Anhui, China\\
    \textsuperscript{\rm 2}University of Science and Technology of China, Anhui, China\\
    \textsuperscript{\rm 3}School of Future Technology, South China University of Technology, Guangdong, China\\
    xuyue\_00@mail.ustc.edu.cn, ftlichenghang777@mail.scut.edu.cn, yimingzhang@mail.ustc.edu.cn, zjin@scut.edu.cn, iomgaaycz@gmail.com, yychen@iim.ac.cn
}

\begin{document}

\maketitle

\begin{abstract}
The growing volume of academic literature has increased the need for automated survey generation, particularly in rapidly changing fields. Current systems focus on the one-shot quality of the output, and they treat generation as an opaque process. They pay little attention to how the model fails during writing. We take the opposite view. Recognizing and attributing failure is a source of quality and a more inspectable way to write. Apart from the backbone's inherent randomness, the errors in long-form writing are complex but structured. We therefore divide the writing into fine-grained steps and record them as a graph. On this graph we build an automatic attribution mechanism that handles these error patterns without an LLM-as-a-Judge. The system then maintains an explicit, inspectable account of its own writing state. It also reports its previously opaque writing process, so that humans can review it in a targeted way. Our experiments show that greater attention to failure modes improves generation quality. We evaluate MetaWriter on two public benchmarks, SurveyBench for computer-science surveys and SurveyLens for cross-disciplinary writing. Because existing benchmarks assess mainly surface quality, we build MetaBench to evaluate content and citation quality in greater depth. The results show that MetaWriter outperforms existing systems and makes human review more efficient.
\end{abstract}

\begin{links}
    \link{Code}{https://github.com/xuyuezoe/Meta-Writer}
\end{links}

\section{Introduction}

In fast-moving fields, a survey is often the first step into a research area, and reviewing prior literature is an essential part of science \citep{webster2002analyzing}. Yet writing one takes great manual effort. As LLMs speed up academic output, surveys soon become outdated, and the need for high-quality automated survey writing has grown. Automated survey generation has therefore become a key task in LLM-driven scientific writing.

\begin{figure}[!t]
\centering
\includegraphics[width=0.88\columnwidth]{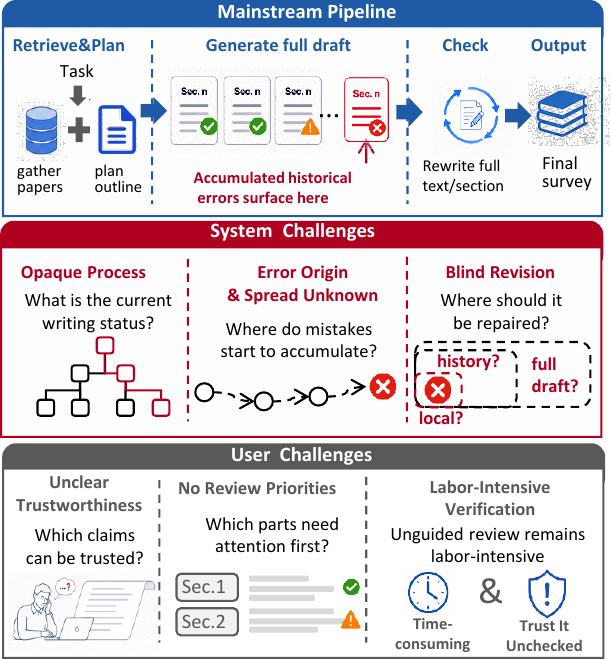}
\caption{Pain points of existing survey generation systems.}
\label{fig:motivation}
\end{figure}

A few systems address this task, among them AutoSurvey, SurveyForge, and LiRA \citep{wang2024autosurvey, yan2025surveyforge, go2026lira}. Most follow a retrieve--outline--generate workflow. Their effort goes into stronger retrieval or better generation quality, and none keeps an explicit model of its writing process or attributes its own failures, the root problem behind the two challenges below (Figure~\ref{fig:motivation}).

First, the generation process is uncontrollable, and its output stays far from human writing. A person drafts, checks, and revises as they go, but current systems produce a whole draft, then discard it and start over. An opaque process lacks fine-grained checking and error attribution, so the system cannot correct its course while it writes. The output then diverges from human writing, with incomplete structure, style and information drift, and a length too short or too long.

Second, the same opacity blocks human oversight. The user receives a finished survey with no record of how it was written, where the model struggled, or what it is unsure about. A survey runs to tens of thousands of words, so checking every claim by hand is impractical, and with no signal of where errors or uncertainty concentrate, review cannot be targeted. The user must read everything or trust it unchecked, and neither is acceptable where reliability matters.

To address these challenges, we propose MetaWriter, an automated survey-writing system with process-level metacognition. We call a process governable when every decision is recorded, every failure is traceable to the decision that caused it, and every repair is confined to what that decision affected. Apart from the backbone's inherent randomness, the errors of survey writing are not arbitrary. They arise at identifiable points and can be controlled once the process is explicit. We make three contributions.

\begin{itemize}
\item \textbf{Governable process modeling.} We represent the opaque writing process as explicit state, a Decision Trace Graph for what is decided and a Discourse State Ledger for what is promised. This makes it visible and controllable, so the system can self-correct and a human can review where it matters.
\item \textbf{Failure analysis and judge-free attribution.} We analyze how long-form generation fails and derive an attribution mechanism. It traces each failure to the earliest responsible graph node and repairs it there with no LLM-as-a-Judge.
\item \textbf{A benchmark for deeper, human-aligned evaluation.} We build MetaBench to close two gaps in survey evaluation. It scores structure and content, including citation correctness and use, beyond surface metrics, and calibrates thresholds on human reviews, not hand-set rules.
\end{itemize}

\section{Related Work}\label{sec:relwork}
\paragraph{Automated survey generation.}
Early work treats survey writing as a one-pass pipeline of retrieval, outlining, and generation. STORM pre-writes through multi-perspective questioning and retrieval \citep{shao2024storm}, AutoSurvey drafts sections in parallel and refines them afterward \citep{wang2024autosurvey}, and SurveyForge adds outline heuristics and memory-driven retrieval \citep{yan2025surveyforge}. Later systems such as SurveyGen-I, SurveyX, and AutoSurvey2 strengthen evolving planning and citation quality \citep{chen2025surveygeni, liang2025surveyx, autosurvey2}, while LiRA assigns outlining, writing, editing, and reviewing to separate agents \citep{go2026lira}. FRAME brings this to medical writing, where a generator, an evaluator, and a reflector revise a manuscript through metric-driven feedback \citep{yu2025frame}. That feedback scores the text rather than the process, so a low score does not say which decision caused it. SciSage reflects with an LLM and rewrites in full on any feedback \citep{shi2025scisage}, and SurveyGen improves retrieval but never verifies the text \citep{bao2025surveygen}. Others bring in graph structure, with SurveyG building a hierarchical citation graph and HiReview a topic taxonomy tree \citep{nguyen2025surveyg, hu2024hireview}, yet these graphs describe the content rather than the writing process. In all of them, where an error comes from, how it spreads, and how it is repaired stay invisible during generation. MetaWriter models the writing process as a graph, so a problem is attributed to a specific section and fixed as the draft is produced, not through a full rewrite afterward.

\paragraph{Long-form generation and long-range consistency.}
Work on long-form generation follows two lines. One line of work targets the model itself. LongWriter extends output length through divide-and-conquer data synthesis \citep{bai2024longwriter}, RecurrentGPT and DOME keep long-range state in external memory or a knowledge graph \citep{zhou2023recurrentgpt, dome2024}, and a dynamic entity memory keeps entity use consistent in narrative generation \citep{papalampidi2022entities}. A second line builds benchmarks, including ProxyQA, Suri, and LongGenBench \citep{tan2024proxyqa, pham2024suri, wu2024longgenbench, liu2024longgenbench}. Recent work also shows substantial length volatility, with output length unstable across runs \citep{he2026stable}. The model-side methods reduce information drift and entity forgetting through training, decoding, or heuristic memory, but none provides an attributable, governable process. MetaWriter maintains long-range dependencies explicitly on the graph, so drift, forgetting, style shift, and length collapse are located and corrected during generation. Appendix~\ref{app:capabilities} compares representative systems in a capability taxonomy.

\section{The MetaWriter Framework}\label{sec:framework}

\begin{figure*}[t]
\centering
\includegraphics[width=\textwidth]{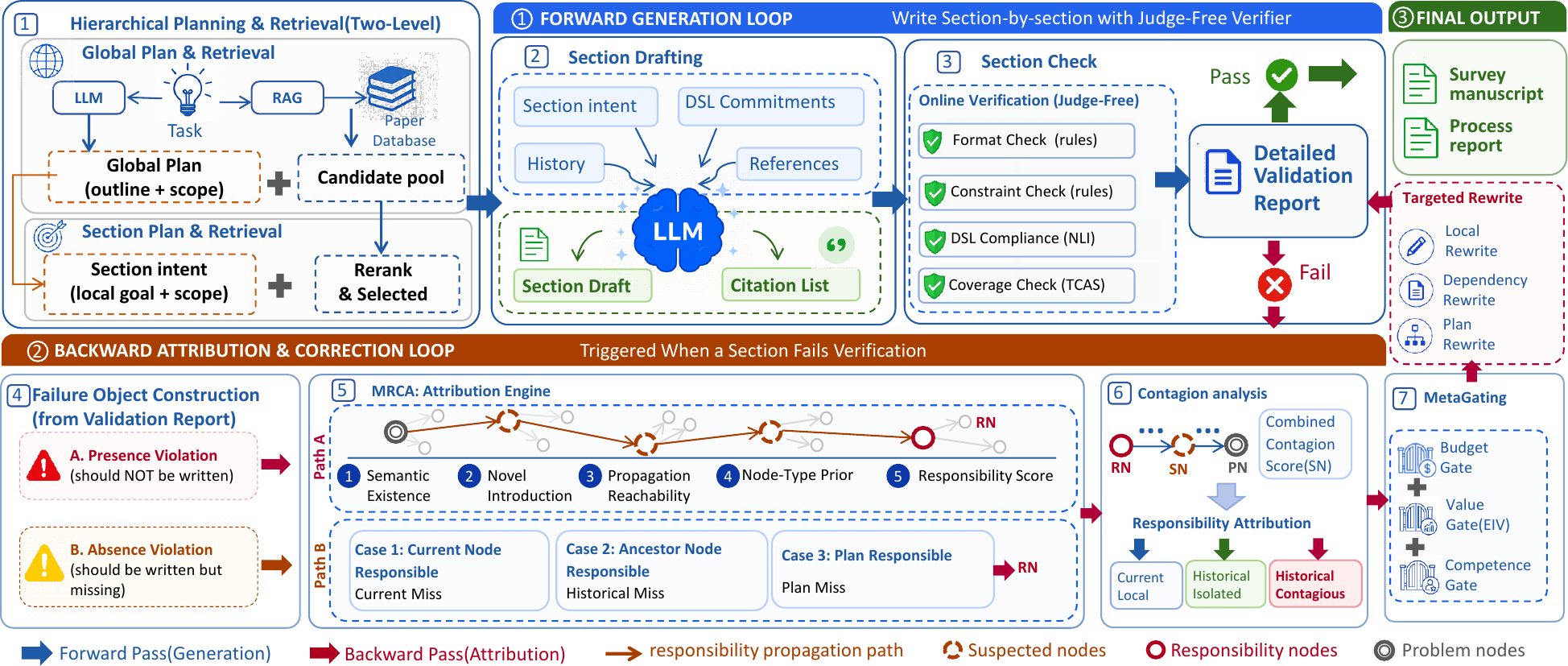}
\caption{Overview of MetaWriter.}
\label{fig:overview}
\end{figure*}

MetaWriter records generation in two structures (Figure~\ref{fig:overview}): a Decision Trace Graph over how each section was produced and a Discourse State Ledger over its cross-section commitments.

\paragraph{Decision Trace Graph (DTG).}
The DTG is a directed acyclic graph whose nodes are a section's intent, decisions, content, and diagnosis, joined by typed, weighted edges (Appendix~\ref{app:state}). Acyclicity localizes a fault to nodes, so its origin and spread become graph queries.

\paragraph{Discourse State Ledger (DSL).}
The DSL is a commitment ledger over the DTG. From the generated text it extracts typed commitments, an \textsc{established-claim}, a \textsc{forward-commitment}, an \textsc{unresolved-issue}, a \textsc{tentative-claim}, and a \textsc{discourse-policy}, linked by \emph{supports}, \emph{conflicts}, and \emph{resolves} relations. Before writing a section we score every entry for salience against what that section must cover (Appendix~\ref{app:state}), and inject the selected entries into the generator.

\subsection{The Generation Loop}\label{ssec:gen}
The forward pass turns one outline item into an accepted section. A planner expands the item into a structured intent giving its goal, scope boundary, obligations to advance, and target length, and two-level embedding retrieval grounds it at the global and section levels. The selected DSL commitments then enter the prompt as hard constraints, and the writer drafts from that intent, the retrieved references, and those commitments, with inline citation markers.

Every section is verified before acceptance using only rules, embeddings, and a local NLI model, so the decision is reproducible and free of any generative LLM judge. Four layers run in order. The first checks format. The second applies the staged constraints. The third tests DSL compliance, where the NLI model flags any sentence that contradicts an active commitment. The fourth scores coverage,
\begin{equation}
\mathrm{TCAS}=w_{\mathrm{TC}}\,\mathrm{TC}+w_{\mathrm{CS}}\,\mathrm{CS}+w_{\mathrm{LA}}\,\mathrm{LA},
\end{equation}
where $\mathrm{TC}$, $\mathrm{CS}$, and $\mathrm{LA}$ are topic coverage, the constraint pass rate, and length adherence, with weights $0.5$, $0.3$, and $0.2$. A section is accepted when $\mathrm{TCAS}$ reaches the passing threshold and no blocking violation fired in the first three layers (Appendix~\ref{app:verifier}). The report records outcome, score, typed violations, and warnings, decides acceptance, and becomes the section's diagnosis node for the correction loop.

\subsection{The Correction Loop}\label{ssec:corr}
The correction loop analyzes and attributes each failure at the node level, with no LLM judge, which keeps errors from accumulating and avoids tearing down the whole draft.

\paragraph{Routing a failure to a path.}
MRCA reads the failure report the verifier produced, not free text. It maps the check that fired into three attribution parameters, the type $\tau$, the class, and the captured content (Appendix~\ref{app:mrca}). The class sets the direction of attribution. A presence violation means the section wrote what it should not, such as a claim contradicting an earlier commitment, and it goes to Path A over the DTG. An absence violation means the section omitted what it should have, such as an assigned topic, and it goes to Path B over the plan.

\paragraph{Path A.}
Path A searches the DTG for the earliest node that introduced the wrong content. It works over the failed section's ancestor closure $\mathrm{GF}=\mathrm{Anc}(s_f)\cup\{s_f\}$, takes the recorded chunks as the violated claims $H$, and scores every node through three signals that multiply into one responsibility.

We first ask how strongly a node expresses a violated claim. A raw cosine is not comparable across claims, since a broad claim scores high everywhere and a narrow one low everywhere, so we calibrate it. For a claim $h$ and a node $v$,
\begin{equation}
p_h(v)=\sigma\!\left(\frac{\max_{w\in\mathcal{W}(v)}\cos(E(h),E(w))-\theta_h}{T_h}\right),
\end{equation}
where $\sigma$ is the logistic sigmoid, $\mathcal{W}(v)$ the content windows of $v$, $E$ the embedding, and $\theta_h,T_h$ the per-claim calibration.

Because a node is responsible for what it introduces and not for what it inherits, we then subtract the mass its parents already explain. With a noisy-or parent estimate $\hat p_h(v)=1-\prod_{u\in\mathrm{Pa}(v)}(1-w_{uv}\,p_h(u))$, we keep only the excess,
\begin{equation}
\alpha_F(v)=\max_{h\in H}\max\!\big(0,\;p_h(v)-\hat p_h(v)\big),
\end{equation}
so a pure inheritor scores near zero.

Introducing the error matters only if it can reach the failed section, so a single reverse pass from $s_f$ then propagates responsibility back through the graph,
\begin{equation}
\rho(v)=1-\prod_{(v,u)\in E}(1-w_{vu}\,\rho(u)),\qquad \rho(s_f)=1,
\end{equation}
so $\rho(v)$ decays along any single path and grows only with the number of weighted paths from $v$ to the failure.

Different node types also tend to cause different failures, so a prior $\lambda(v,\tau)$ reweights each node by the failure type $\tau$, favoring planning nodes for a \textsc{scope} fault and content nodes for a \textsc{consistency} fault (Appendix~\ref{app:mrca}).

Finally the three signals multiply and normalize over the closure into one responsibility,
\begin{equation}
\mathrm{resp}(v)=\frac{\alpha_F(v)\,\rho(v)\,\lambda(v,\tau)}{\sum_{u\in\mathrm{GF}}\alpha_F(u)\,\rho(u)\,\lambda(u,\tau)},
\end{equation}
and the highest-scoring node is the one MRCA holds responsible.

\begin{table*}[t]
\centering
\small
\begin{tabular*}{\textwidth}{@{\extracolsep{\fill}}llcll@{}}
\toprule
Score & Dimension & LLM judge & Signal source & Scoring rule \\
\midrule
Article entity recall  & Content   & \xmark & task entity set               & recalled entities \\
Coverage score         & Content   & \cmark & proxy questions               & normalized $1$--$5$ coverage rubric \\
Length adherence       & Structure & \xmark & task word budget              & $\min(W/B,\,B/W)$ \\
Citation count/density & Citation  & \xmark & human-review density prior    & banded citations per $1$k words \\
Section distribution   & Citation  & \xmark & six-slot citation prior       & weighted citation-share penalty \\
Source balance         & Citation  & \xmark & human-review source-use prior & penalty on max source share \\
Citation quality F1    & Citation  & \cmark & citation manifest $+$ judge   & precision/recall F1 with recall scaling \\
\bottomrule
\end{tabular*}
\caption{The seven MetaBench scoring signals by dimension.}
\label{tab:metabench-metrics}
\end{table*}

\paragraph{Path B.}
Path B audits the plan for the node that dropped a required obligation. It checks the recorded obligation against the topics the plan assigned each section, a structural match rather than an embedding search, with three cases. In the first, the current section was assigned the obligation but did not deliver it, so the fault is local and MRCA returns \textsc{current-local} and rewrites the section with a targeted instruction to cover the obligation. In the second, the current section was never assigned the obligation but an earlier one was and failed to deliver it, so MRCA marks that earlier section as the responsible node and passes it to the contagion test below. In the third, no section was ever assigned the obligation, so the plan itself omitted it, and MRCA adds it to the current section and updates the plan, returning \textsc{current-local} and leaving untouched the history that never carried it.

\paragraph{Sizing the repair.}
With the responsible node fixed, MRCA picks one of three scopes by how far the error spread, using two tests. Test one compares responsibility on the current section ($R_{\mathrm{cur}}$) against its history ($R_{\mathrm{hist}}$), and when the former dominates, $R_{\mathrm{cur}}\ge\eta\,R_{\mathrm{hist}}$ with $\eta{=}0.8$, the scope is \textsc{current-local}, a rewrite of that section alone.

Otherwise the top historical node $r=\arg\max_{v\notin s_f}\mathrm{resp}(v)$ is to blame, and test two measures how far its error spread over the set $J$ of sections strictly between $r$ and $s_f$,
\begin{equation}
C(r)=\frac{1}{|J|}\sum_{j\in J} U_j\,Q_j\,M_j,
\end{equation}
where $U_j=1-(1-P_j)(1-D_j)(1-S_j)$ is how strongly $r$ reaches $s_j$ through the graph ($P_j$), the ledger ($D_j$), or shared content ($S_j$), $Q_j$ how close $s_j$ sits to its passing threshold, and $M_j$ how much its warnings echo the failure (Appendix~\ref{app:mrca}). When $C(r)$ or the count of contaminated sections crosses a fixed threshold the scope is \textsc{historical-contagious}, a rollback regenerating from $r$ onward, otherwise, or when $J$ is empty, \textsc{historical-isolated}, a fix of $r$ and a re-run of $s_f$.

When several checks fail at once, MRCA attributes each separately and runs the widest scope, subsuming the rest.

\paragraph{MetaGating.}
The cheap scopes, a local rewrite or an isolated fix, always run, so a hard structural failure is always repaired. A rollback regenerates from an earlier section onward, spends many tokens, and can fail, so MetaGating admits it only when three gates hold together.

The first is budget, since some rollback budget must remain or it is refused outright. The second is value, since the expected intervention value must be non-negative,
\begin{equation}
\mathrm{EIV}=P(\text{success})\,\Delta Q-\kappa,
\end{equation}
where $P(\text{success})$ is the repair success rate at the current error tier, $\Delta Q=\max(0,\,\theta_{\mathrm{pass}}-\text{score})$ is the gap to the passing threshold, and $\kappa$ is the repair's extra tokens as a fraction of the remaining budget, so the gate opens only when the expected quality gain outweighs the cost.

The third is competence. The same rate $P(\text{success})$ must itself clear a threshold, so MetaGating stands down on tiers it has proven unable to diagnose. A repair counts as a success when the section passes the next deterministic check. The rate starts from a fixed prior and is updated online from this run's earlier repairs at that tier, so it uses only the run's own history, with no held-out or training split. When all three gates hold the rollback runs, otherwise MetaWriter rewrites locally and logs the declined rollback.

\begin{table*}[t]
\centering\small
\begin{tabular*}{\textwidth}{@{\extracolsep{\fill}}l cc c ccc c}
\toprule
 & \multicolumn{2}{c}{SAM-R} & SAM-O & \multicolumn{3}{c}{SAM-C sub-scores} & SAM-C \\
\cmidrule(lr){2-3}\cmidrule(lr){5-7}
System & InpCov$\uparrow$ & RefCov$\uparrow$ & Ovr.$\uparrow$ & Struct$\uparrow$ & Rel$\uparrow$ & Cov$\uparrow$ & avg$\uparrow$ \\
\midrule
Human-Written                           & -- & $0.6294$ & $87.62$ & -- & -- & -- & -- \\
\midrule
Direct LLM   & -- & -- & $71.60$ & $71.60$ & $76.32$ & $63.32$ & $70.41$ \\
AutoSurvey   & $0.1403$ & $0.2456$ & $82.77$ & $73.86$ & $70.80$ & $71.30$ & $71.99$ \\
SurveyForge  & $0.2109$ & $0.4254$ & $85.30$ & $78.30$ & $83.60$ & $\mathbf{77.26}$ & $79.72$ \\
\textbf{MetaWriter (ours)}              & $\mathbf{0.2598}$ & $\mathbf{0.4416}$ & $\mathbf{86.79}$ & $\mathbf{82.28}$ & $\mathbf{91.63}$ & $77.02$ & $\mathbf{83.64}$ \\
\bottomrule
\end{tabular*}
\caption{Absolute SAM scores on SurveyBench.}
\label{tab:sam-abs}
\end{table*}

\paragraph{Process report.}
Alongside the survey, MetaWriter emits a process report with two functions. For the system, it combines the attribution graph with the model's own generation-time confidence to quantify uncertainty at each point, which guards against overconfidence. For the human, it ranks the open issues by content risk times uncertainty. Each issue names the failure, locates it at a section or the whole text, and states one concrete review action, so review stays targeted and cheap. Appendix~\ref{app:report} gives a full example.

\section{MetaBench}\label{sec:metabench}
We build MetaBench to measure two things that general benchmarks leave hard to see, how precise a system is and whether it cites correctly \citep{wang2024autosurvey, yan2025surveyforge, go2026lira}. Medical writing tolerates little vagueness, so imprecise synthesis and loose causal language surface as measurable drops. And where prior benchmarks score citations mostly by presence, MetaBench also checks whether each citation is correct and well placed across sections. A retrieval corpus of $2{,}017$ primary clinical papers from PubMed Central grounds generation, and a separate corpus of $300$ expert-written reviews calibrates every threshold, so standards come from how experts write rather than a hand-set rule. Experts select $50$ of these reviews by journal standing, content, and writing quality, and we derive one task from each. A task gives the topic, word budget, six-section outline, entity set, and proxy questions, and asks for a full medical survey. The source review is the gold standard, held out of the retrieval corpus, so the system grounds on primary literature instead of reconstructing an existing review.

\paragraph{Metrics.}
Table~\ref{tab:metabench-metrics} defines the seven signals. Entity recall, length adherence, and the citation quality F1 follow the metric design of LiRA~\citep{go2026lira}. Let $y$ be the generated body without the reference list, and clip every score to $[0,1]$.

The two \emph{content} metrics are article entity recall (ER) over the task entity set $E_t$ and coverage score (Cov) from a judge's $1$--$5$ rubric on the proxy questions $Q$,
\[
\mathrm{ER}=\frac{|\{e\in E_t:\ e\in y\}|}{|E_t|},\qquad
\mathrm{Cov}=\frac{1}{|Q|}\sum_{q\in Q}\frac{r_q-1}{4}.
\]
The \emph{structure} metric is length adherence, $\mathrm{LA}=\min(W/B,\,B/W)$ for body length $W$ and budget $B$.
The four \emph{citation} metrics are citation count/density (CD), section distribution (SD), source balance (SB), and citation quality F1 (CQ),
\[
\mathrm{CD}=\phi_{\mathrm{dens}}(1000\,C/W),\qquad
\mathrm{SD}=1-\sum_s p_s\,\ell_s(q_s),
\]
\[
\mathrm{SB}=\phi_{\mathrm{bal}}(\max_j C_j/C),\qquad
\mathrm{CQ}=\frac{2PR}{P+R},
\]
where $C$ is the body citation count and $C_j$ the count for source $j$, $\phi_{\mathrm{dens}}$ maps citation density to a score against an expert band, $q_s$ is the citation share of review slot $s$ with prior share $p_s$ and penalty $\ell_s$, $\phi_{\mathrm{bal}}$ maps the top single-source share to a score against expert thresholds, and CQ's precision $P$ and recall $R$ come from a judge deciding, per citation, whether it is necessary and whether it supports its claim. $R$ is computed over the cited claims, and uncited claims enter only through a scaling of $R$ by the article's claim count. Only Cov and CQ use the judge, and the other five are deterministic (Appendices~\ref{app:metrics} and~\ref{app:validity}).

\section{Experiments}\label{sec:exp}

This section answers the following questions.

\begin{itemize}
\item \textbf{Q1.} Does governing the process produce better surveys than existing systems on the reference, outline, and content dimensions? (Sec.~\ref{ssec:surveyforge})
\item \textbf{Q2.} Does the gain extend to citation correctness and structural discipline, which surface metrics miss, and does it hold across backbone models? (Sec.~\ref{ssec:metabench-res})
\item \textbf{Q3.} Does MRCA find a failure's true source? (Sec.~\ref{ssec:attribution})
\item \textbf{Q4.} Does each of the repair loop, the ledger, the verifier, and attribution add to the gain? (Sec.~\ref{ssec:ablation})
\item \textbf{Q5.} Does the process report make human review of a finished survey more effective without inducing over-reliance? (Sec.~\ref{ssec:human})
\end{itemize}

\subsection{Public Benchmarks}\label{ssec:surveyforge}
\begin{table}[t]
\centering
\small
\begin{tabular}{@{}l*{5}{@{\hspace{7pt}}c}@{}}
\toprule
 & \multicolumn{3}{c}{Outline Comparison} & \multicolumn{2}{c}{Content Comparison} \\
\cmidrule(lr){2-4}\cmidrule(lr){5-6}
System & Score & Comp. & Human & Score & Human \\
       & WR    & WR    & Eval  & WR    & Eval  \\
\midrule
MetaWriter  & $73\%$ & $64\%$ & $72\%$ & $80\%$ & $88\%$ \\
SurveyForge & $27\%$ & $36\%$ & $28\%$ & $20\%$ & $12\%$ \\
\midrule
MetaWriter & $87\%$ & $82\%$ & $83\%$ & $91\%$ & $78\%$ \\
AutoSurvey & $13\%$ & $18\%$ & $17\%$ & $9\%$  & $22\%$ \\
\midrule
SurveyForge & $77\%$ & $75\%$ & $76\%$ & $70\%$ & $79\%$ \\
AutoSurvey  & $23\%$ & $25\%$ & $24\%$ & $30\%$ & $21\%$ \\
\bottomrule
\end{tabular}
\caption{Pairwise win rates from judges and human reviewers.}
\label{tab:sam-wr}

\end{table}
SurveyBench~\citep{yan2025surveyforge} covers ten computer-science topics over about $600{,}000$ arXiv papers and $20{,}000$ surveys, scoring generated surveys against human ones. SurveyLens~\citep{guo2026surveylens} rates surveys on a $1$--$5$ rubric across ten disciplines and macro-averages them. For fairness each benchmark keeps its original configuration for all systems. Tables~\ref{tab:sam-abs} and~\ref{tab:sam-wr} use SurveyForge's, a GPT-4o-mini backbone with GPT-4o and Claude-3.5-Sonnet judges, and Table~\ref{tab:surveylens} uses SurveyLens's, with Qwen3-30B-A3B as backbone and judge. Every task runs ten times, and MetaWriter's own settings stay fixed across all benchmarks and backbones. MetaWriter leads on every SAM score except the coverage sub-score of SAM-C (Table~\ref{tab:sam-abs}). Table~\ref{tab:sam-wr} gives pairwise win rates by judge score (Score WR), direct judge comparison (Comp.\ WR), and human reviewers (Human Eval). MetaWriter also scores highest in every SurveyLens discipline (Table~\ref{tab:surveylens}), so governing the process does not cost surface quality.

\begin{figure}[!t]
\centering
\includegraphics[width=0.9\columnwidth]{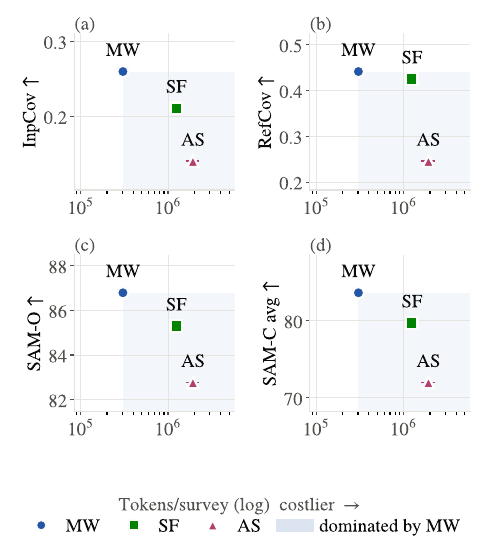}
\caption{Quality against cost on SurveyBench. Upper left is better. Horizontal bars give $\pm 1$ std of cost over ten topics.}
\label{fig:cost-pareto}
\end{figure}

\paragraph{Generation cost.}
MetaWriter spends $0.30$M tokens per survey, against $1.24$M for SurveyForge and $1.93$M for AutoSurvey. Figure~\ref{fig:cost-pareto} places it up and left of both on InpCov, RefCov, SAM-O, and SAM-C, so it is cheaper and better.

\subsection{MetaBench}\label{ssec:metabench-res}
\begin{table*}[t]
\centering\small
\begin{tabular*}{\textwidth}{@{\extracolsep{\fill}}l cccccccccc c}
\toprule
System & Edu & Med & Bio & Soc & Phys & Psy & Eng & Env & CS & Bus & Avg. \\
\midrule
AutoSurvey              & $3.29$ & $3.68$ & $3.63$ & $3.10$ & $3.44$ & $2.99$ & $3.61$ & $3.64$ & $3.64$ & $3.43$ & $3.45$ \\
SurveyForge             & $3.33$ & $3.84$ & $3.23$ & $3.23$ & $3.63$ & $3.38$ & $3.74$ & $3.52$ & $3.40$ & $3.41$ & $3.47$ \\
AutoSurvey2             & $2.38$ & $2.45$ & $1.90$ & $2.21$ & $2.56$ & $2.07$ & $2.56$ & $2.35$ & $2.45$ & $2.32$ & $2.33$ \\
InteractiveSurvey~\citep{wen2025interactivesurvey} & $2.81$ & $3.44$ & $2.79$ & $1.62$ & $3.42$ & $2.64$ & $3.49$ & $2.98$ & $3.39$ & $2.88$ & $2.95$ \\
LLM$\times$MapReduce-V2~\citep{wang2025mapreducev2} & $3.11$ & $3.34$ & $3.11$ & $2.89$ & $3.14$ & $3.47$ & $3.24$ & $3.19$ & $3.24$ & $2.73$ & $3.15$ \\
SurveyX                 & $2.85$ & $3.14$ & $3.30$ & $2.57$ & $3.04$ & $2.97$ & $3.41$ & $3.05$ & $3.05$ & $2.74$ & $3.01$ \\
SciSage                 & $2.84$ & $3.06$ & $3.04$ & $2.59$ & $3.00$ & $2.63$ & $2.65$ & $2.77$ & $2.77$ & $2.75$ & $2.81$ \\
\textbf{MetaWriter (ours)} & $\mathbf{4.11}$ & $\mathbf{4.18}$ & $\mathbf{3.86}$ & $\mathbf{4.24}$ & $\mathbf{3.67}$ & $\mathbf{4.00}$ & $\mathbf{3.93}$ & $\mathbf{3.93}$ & $\mathbf{4.31}$ & $\mathbf{3.96}$ & $\mathbf{4.02}$ \\
\bottomrule
\end{tabular*}
\caption{Discipline-aware rubric scores on SurveyLens.}
\label{tab:surveylens}
\end{table*}
\begin{table*}[t]
\centering\small
\begin{tabular*}{\textwidth}{@{\extracolsep{\fill}}l c cc c cccc}
\toprule
 & & \multicolumn{2}{c}{Content} & Structure & \multicolumn{4}{c}{Citation} \\
\cmidrule(lr){3-4}\cmidrule(lr){6-9}
System & Ov$\uparrow$ & ER$\uparrow$ & Cov$\uparrow$ & LA$\uparrow$ & CD$\uparrow$ & SD$\uparrow$ & SB$\uparrow$ & CQ$\uparrow$ \\
\midrule
AutoSurvey                 & $0.6615$ & $0.6210$ & $0.8007$ & $0.3411$ & $0.7610$ & $0.6320$ & $\mathbf{0.9637}$ & $0.5109$ \\
SurveyForge                & $0.5464$ & $0.5107$ & $0.7533$ & $0.6802$ & $0.4264$ & $0.4716$ & $0.9367$ & $0.0461$ \\
\textbf{MetaWriter (ours)} & $\mathbf{0.8045}$ & $\mathbf{0.6862}$ & $\mathbf{0.8362}$ & $\mathbf{0.7798}$ & $\mathbf{0.8422}$ & $\mathbf{0.8244}$ & $0.9615$ & $\mathbf{0.7016}$ \\
\bottomrule
\end{tabular*}
\caption{Main comparison on MetaBench, averaged over three backbones. Ov is the unweighted mean of the seven metrics.}
\label{tab:main}
\end{table*}
MetaBench (Sec.~\ref{sec:metabench}) measures precision and citation correctness more deeply than public benchmarks. We run three backbones, GLM-5.1, GPT-5.4, and DeepSeek-V4-Flash, with ten runs per task. Table~\ref{tab:main} averages over backbones, and Appendix~\ref{app:main-full} gives each. MetaWriter has the highest overall score on all three backbones. On average it also shows the strongest length adherence, while the other two often ignore the target length and write overlong text. Its top CQ score further shows its claims stay most aligned with the cited literature, supporting more accurate generation. LiRA is not tabulated. It takes a reference list as input and outputs none, so its citation metrics cannot be computed.

\subsection{Attribution Fidelity}\label{ssec:attribution}
Downstream scores cannot show what MRCA does when it attributes, so we run a poisoning experiment on DeepSeek-V4-Flash runs. From $100$ randomly sampled MetaBench runs we collect $530$ natural errors of real generation. GLM-5.1 only rewrites and classifies them, and an expert keeps the $516$ with a well-defined poisoned node. These faults cover all node types in the graph. Each trial injects a fault of a randomly drawn type at a node with no manual choice, pairs it with its downstream alarm, and checks whether MRCA names that node.

\paragraph{Localization.}
Acc@1 counts how often the top-ranked node is the poisoned one. Acc@3 relaxes that to the top three, and MRR averages the reciprocal of the true source's rank, or how near the top it sits. MRCA also returns the sections it would regenerate, and Scope-R counts how often that set contains the poisoned one, so the fault is still removed when the top-ranked node is wrong. Calls counts generative-LLM calls over all cases. Reading the same closure, MRCA leads the judge on every metric in Table~\ref{tab:attribution} without one generative-LLM call. For reference, three simpler tracers reach Acc@1 of $0.325$ (similarity), $0.250$ (graph structure), and $0.295$ (always the previous section) on the same faults.

\begin{table}[t]
\centering\small
\begin{tabular*}{\columnwidth}{@{\extracolsep{\fill}}lccccc@{}}
\toprule
Method & Acc@1 & Acc@3 & MRR & Scope-R & Calls \\
\midrule
LLM judge      & $0.310$ & $0.853$ & $0.583$ & -- & $516$ \\
\midrule
\textbf{MRCA}  & $\mathbf{0.684}$ & $\mathbf{0.890}$ & $\mathbf{0.757}$ & $\mathbf{0.901}$ & $\mathbf{0}$ \\
\bottomrule
\end{tabular*}
\caption{MRCA attribution fidelity against an LLM judge.}
\label{tab:attribution}
\end{table}

\begin{table}[t]
\centering\small
\begin{tabular*}{\columnwidth}{@{\extracolsep{\fill}}l*{7}{@{\hspace{3pt}}c}@{}}
\toprule
Distance & $d{=}1$ & $d{=}2$ & $d{=}3$ & $d{=}4$ & $d{=}5$ & $d{=}6$ & $d{=}7$ \\
\midrule
LLM judge & $0.375$ & $0.266$ & $0.370$ & $0.250$ & $0.275$ & $0.250$ & $0.167$ \\
\textbf{MRCA} & $\mathbf{0.656}$ & $\mathbf{0.641}$ & $\mathbf{0.726}$ & $\mathbf{0.789}$ & $\mathbf{0.800}$ & $\mathbf{0.950}$ & $\mathbf{0.917}$ \\
\bottomrule
\end{tabular*}
\caption{Attribution accuracy by distance ($n{=}516$ each).}
\label{tab:attribution-distance}
\end{table}

\begin{table}[t]
\centering\small
\begin{tabular*}{\columnwidth}{@{\extracolsep{\fill}}lcc@{}}
\toprule
Responsibility score & Acc@1 & $\Delta$ \\
\midrule
MRCA (full) & $0.684$ & -- \\
\midrule
\quad $-\,\alpha_F$ & $0.250$ & $-0.434$ \\
\quad $-\,\rho$ & $0.637$ & $-0.047$ \\
\quad $-\,\lambda$ & $0.445$ & $-0.239$ \\
\bottomrule
\end{tabular*}
\caption{Component ablation of the responsibility score.}
\label{tab:mrca-components}
\end{table}

\begin{table*}[t]
\centering\small
\begin{tabular*}{\textwidth}{@{\extracolsep{\fill}}l c cc c cccc}
\toprule
 & & \multicolumn{2}{c}{Content} & Structure & \multicolumn{4}{c}{Citation} \\
\cmidrule(lr){3-4}\cmidrule(lr){6-9}
Ablation & Ov$\uparrow$ & ER$\uparrow$ & Cov$\uparrow$ & LA$\uparrow$ & CD$\uparrow$ & SD$\uparrow$ & SB$\uparrow$ & CQ$\uparrow$ \\
\midrule
Repair loop $\rightarrow$ accept as generated & $0.6277$ & $0.5714$ & $0.6409$ & $0.5679$ & $0.5531$ & $0.7667$ & $0.8427$ & $0.4513$ \\
Ledger (DSL) $\rightarrow$ empty state & $0.7749$ & $0.6154$ & $0.7744$ & $\mathbf{0.8958}$ & $0.8226$ & $\mathbf{0.8541}$ & $0.9146$ & $0.5473$ \\
Verifier $\rightarrow$ LLM pass/fail & $0.6915$ & $0.6428$ & $0.7256$ & $0.6881$ & $0.6262$ & $0.7810$ & $0.7996$ & $0.5772$ \\
Attribution (MRCA) $\rightarrow$ local rewrite & $0.7146$ & $0.5175$ & $0.6560$ & $0.8276$ & $0.7541$ & $0.8351$ & $0.8667$ & $0.5451$ \\
\midrule
\textbf{MetaWriter (ours)} & $\mathbf{0.8266}$ & $\mathbf{0.6880}$ & $\mathbf{0.8020}$ & $0.8917$ & $\mathbf{0.9718}$ & $0.8515$ & $\mathbf{0.9535}$ & $\mathbf{0.6276}$ \\
\bottomrule
\end{tabular*}
\caption{Ablation on MetaBench, one component replaced per row.}
\label{tab:ablation}
\end{table*}

\begin{table}[t]
\centering\small
\begin{tabular*}{\columnwidth}{@{\extracolsep{\fill}}lcccc@{}}
\toprule
Condition & Rec$_{\text{all}}\uparrow$ & Rec$_{\text{held}}\uparrow$ & FA$\downarrow$ & Time (min)$\downarrow$ \\
\midrule
Without report & $0.417$ & $0.365$ & $0.306$ & $43.3$ \\
With report    & $0.607$ & $0.470$ & $0.165$ & $35.2$ \\
\midrule
Cliff's $\delta$ & $+0.68$ & $+0.43$ & $-0.80$ & $-0.86$ \\
\bottomrule
\end{tabular*}
\caption{Effect of the process report on human review.}
\label{tab:human}
\end{table}

\paragraph{Distance.}
Each fault is paired with an alarm fired $d$ sections downstream, and MRCA must name the faulty node. In Table~\ref{tab:attribution-distance} MRCA trends upward with $d$ while the LLM judge falls from $0.375$ to $0.167$, so MRCA is strongest at long range, where the judge is weakest. This gain comes through $\alpha_F$, not $\rho$, which decays along a single path and costs only $0.047$ when removed (Table~\ref{tab:mrca-components}). A farther alarm leaves more nodes that inherit the fault, and their parents explain their claim mass, so only the source keeps excess mass. The LLM judge lacks long-range observation, so it searches near the point of collapse and rarely traces further.

\paragraph{Where the signal comes from.}
Removing one factor of the responsibility score at a time lowers accuracy every time, so each contributes. Losing $\alpha_F$ costs the most because it is the only factor that reads the violating content, leaving the score to rank candidates by graph position and node type alone. Losing $\rho$ lets nodes that cannot reach the failure compete with those that can, and losing $\lambda$ lets the long intent nodes outscore the content nodes that carry the claim.

\subsection{Ablation Study}\label{ssec:ablation}
Table~\ref{tab:ablation} replaces one component at a time with the rest fixed. It uses DeepSeek-V4-Flash alone, so its full row differs from the three-backbone average in Table~\ref{tab:main}. Accepting sections as generated leaves detected faults unresolved and is weakest, $0.6277$ Ov with the lowest CD ($0.5531$) and CQ ($0.4513$). Emptying the DSL erases prior commitments, so later sections lose cross-section control while local fluency stays strong: LA ($0.8958$) and SD ($0.8541$) rise, but Cov ($0.7744$), SB ($0.9146$), and CQ ($0.5473$) fall below the full system. An LLM pass/fail check instead of the deterministic verifier weakens what the loop can enforce; Ov drops to $0.6915$ with lower Cov ($0.7256$), CD ($0.6262$), and SB ($0.7996$). Local rewrite instead of MRCA removes source attribution, so fixes land where the error surfaces, not where it originates: $0.7146$ Ov and the lowest ER ($0.5175$) of the repair variants.

\subsection{Human Review}\label{ssec:human}
Twenty reviewers, PhDs and associate professors in computer science and AI for medicine, review the three systems' surveys on SurveyBench and MetaBench, blind to the system. The first part draws fifty surveys at random and follows the SurveyForge protocol. Reviewers score them under the automated evaluator's rubric, giving the win rate in Table~\ref{tab:sam-wr}. The second draws forty other surveys and tests whether the report improves review. Two experts outside the panel catalog each survey's errors as the gold standard and mark which ones the report surfaces. Reviewers do not see the marks. Two matched groups of ten then read the same surveys, one with the report and one without. Table~\ref{tab:human} reports four quantities: Rec$_{\text{all}}$, how much of the catalog a reviewer finds; Rec$_{\text{held}}$, whether that gain reaches the errors the report never surfaced; FA, whether recall was bought by over-reporting; and Time, the mean time per survey (Appendix~\ref{app:human-metrics}).

Table~\ref{tab:sam-wr} shows MetaWriter wins every pair on both outline and content. With no target length imposed it says more in fewer words, so almost every sentence carries usable content, and its structure keeps a consistent order of time or type that shows how the parts connect. Table~\ref{tab:human} shows the report cuts review time and false alarms while recall rises. Reviewers with the report also find more catalogued errors it never flagged, so it improves review itself.

\section{Conclusion}
Building on graph structure and graph theory, we recast survey writing as a governable process that keeps a clear view of its current state, closer to how humans write. The system drops LLM self-judging in verification and attribution while raising performance and the visibility of the writing process. It helps researchers enter a new field and lowers review effort.

Three limitations remain. Judge-free does not mean LLM-free. An LLM still plans, writes, cites, and extracts the ledger entries and their relations, and that extraction's accuracy is unmeasured, as no gold standard exists. Hallucination also remains possible. Citing only retrieved papers and per-section NLI checks counter it but do not remove it. Finally, it lacks human creativity and depth of thought, left to future work.

\bibliography{metawriter}

\clearpage
\appendix

\section{System Capability Comparison}\label{app:capabilities}
Table~\ref{tab:capabilities} contrasts MetaWriter with prior survey-writing systems across the capabilities a governable process requires, extending the summary in Section~\ref{sec:relwork}, where \cmark marks a supported capability and \xmark an unsupported one.

\section{DTG and DSL Schemas}\label{app:state}
This appendix gives the DTG and DSL schemas, how their nodes and entries are built, and the salience terms referenced in the framework. Table~\ref{tab:dtg-schema} lists the DTG node and edge types with their propagation weights, and Table~\ref{tab:dsl-schema} the DSL commitment types and their injection policy.

\paragraph{How DTG nodes are built.}
The intent node records what the section is expected to achieve. The decision node records the writer's thinking before it produces any text, and why it writes the section that way. The content node records the section text. These three are fields of the structured output the LLM returns while planning and writing the section, not reconstructions made afterward. The diagnosis node is the verifier's report.

\paragraph{How DSL entries are built.}
Commitments are not extracted by rules. After a section is accepted, a model reads it and returns the commitments it carries as typed objects under a fixed schema, and the same model decides the supports, conflicts, and resolves relations between the new entries and the existing ones. These are the only model calls in the state layer, and they build the state that attribution later reads. Attribution itself makes no model call, so the judge-free claim covers the diagnosis and repair decision rather than the whole pipeline. We do not verify the extraction against a reference, which the limitations state.

\paragraph{Salience terms.}
The salience of a ledger entry $e$ for a target section $s$ is $\mathrm{sal}(e,s)=t+r+a+u+m$, and every term is computed at run time. Let $\pi\in[0,1]$ be the relative position of $s$ in the outline. The time term $t$ is $1+2\pi$ for an open \textsc{unresolved-issue} and $\max(0.1,\,1-0.5\pi)$ otherwise, so open issues grow more urgent toward the end while other commitments decay. The reference term $r$ is $0.3$ when $e$ was cited in a recent section and $0$ otherwise. The failure term $a$ is $0.3$ when $e$ was linked to a past verification failure and $0$ otherwise. The urgency term $u$ applies to a \textsc{forward-commitment} with $k\le 2$ sections left, where it is $1-0.4k$, and is $0$ otherwise. The match term $m$ is the Jaccard overlap between the keywords of $e$ and those of $s$.

\section{Experimental Environment}\label{app:env}
Unless otherwise noted, we ran the experiments on Ubuntu 22.04 with four NVIDIA 4090 GPUs. For MetaBench retrieval, we built the vector store with the BGE-M3 embedding model.

\section{Verifier Settings}\label{app:verifier}
The coverage layer weights the three components of $\mathrm{TCAS}$ as $w_{\mathrm{TC}}=0.5$, $w_{\mathrm{CS}}=0.3$, and $w_{\mathrm{LA}}=0.2$. Topic coverage carries the largest weight because a section that misses its assigned topics fails at the level the correction loop can act on, whereas length is the most easily satisfied of the three and carries the least. A section is accepted when $\mathrm{TCAS}$ reaches the passing threshold and no blocking violation fired in the earlier layers.

\section{MRCA Static Maps}\label{app:mrca}
\begin{table*}[t!]
\centering
\small
\setlength{\tabcolsep}{4pt}
\begin{tabular*}{\textwidth}{@{\extracolsep{\fill}}lccccccccc@{}}
\toprule
 & & \multicolumn{3}{c}{Generation} & \multicolumn{3}{c}{Correction} & & \\
\cmidrule(lr){3-5}\cmidrule(lr){6-8}
System & Year & Retr. & Outline & Long-gen & Refine & Attrib. & Judge-free & Report & X-dom. \\
\midrule
Direct LLM                               & --   & \xmark & \xmark & \xmark & \xmark & \xmark & \xmark & \xmark & \xmark \\
Reflexion~\citep{shinn2023reflexion}     & 2023 & \xmark & \xmark & \xmark & \cmark & \xmark & \xmark & \xmark & \xmark \\
Self-Refine~\citep{madaan2023selfrefine} & 2023 & \xmark & \xmark & \xmark & \cmark & \xmark & \xmark & \xmark & \xmark \\
AutoSurvey~\citep{wang2024autosurvey}    & 2024 & \cmark & \cmark & \xmark & \cmark & \xmark & \xmark & \xmark & \xmark \\
LongWriter~\citep{bai2024longwriter}     & 2024 & \xmark & \cmark & \cmark & \xmark & \xmark & \xmark & \xmark & \xmark \\
SurveyForge~\citep{yan2025surveyforge}   & 2025 & \cmark & \cmark & \xmark & \cmark & \xmark & \xmark & \xmark & \xmark \\
SurveyGen-I~\citep{chen2025surveygeni}   & 2025 & \cmark & \cmark & \xmark & \cmark & \xmark & \xmark & \xmark & \cmark \\
LiRA~\citep{go2026lira}                  & 2026 & \cmark & \cmark & \xmark & \cmark & \xmark & \xmark & \xmark & \xmark \\
\textbf{MetaWriter (ours)} & -- & \cmark & \cmark & \cmark & \cmark & \cmark & \cmark & \cmark & \cmark \\
\bottomrule
\end{tabular*}
\caption{Capability comparison with existing survey-writing systems.}
\label{tab:capabilities}
\end{table*}
\begin{table}[t]
\centering\small
\begin{tabular*}{\columnwidth}{@{\extracolsep{\fill}}lp{5.3cm}@{}}
\multicolumn{2}{@{}l}{\textbf{(a) Node types}}\\
\toprule
Node & Records \\
\midrule
\textsc{intent}    & the section's writing goal and boundary \\
\textsc{decision}  & a generation decision taken while writing \\
\textsc{content}   & a produced text span \\
\textsc{diagnosis} & the section's verification outcome: passed checks and violations \\
\bottomrule
\end{tabular*}

\smallskip
\begin{tabular*}{\columnwidth}{@{\extracolsep{\fill}}lcp{4.5cm}@{}}
\multicolumn{3}{@{}l}{\textbf{(b) Edge types}}\\
\toprule
Edge & $w_{uv}$ & From $\to$ to, and meaning \\
\midrule
\textsc{generates}    & $0.90$    & decision$\to$content: the taken decision produces the text \\
\textsc{derived-from} & $0.85$    & intent$\to$entry: the intent derives from the ledger entries that shaped it \\
\textsc{dsl-injected} & salience  & entry$\to$content: strength is the entry salience \\
\textsc{references}   & $\cos$    & content$\to$content: semantic reference depth \\
\textsc{guides}       & $0.60$    & intent$\to$decision: the intent guides the writing decision \\
\bottomrule
\end{tabular*}
\caption{The DTG schema.}
\label{tab:dtg-schema}
\end{table}
\begin{table}[t]
\centering\small
\begin{tabular*}{\columnwidth}{@{\extracolsep{\fill}}lp{5.0cm}@{}}
\toprule
CommitmentType & Meaning and injection policy \\
\midrule
\textsc{established-claim}  & a settled proposition later sections may not contradict; injected by salience \\
\textsc{forward-commitment} & an explicit promise to later text; always injected \\
\textsc{unresolved-issue}   & an open question; grows more salient the longer it stays open; always injected \\
\textsc{tentative-claim}    & a provisional claim; not injected as a hard constraint \\
\textsc{discourse-policy}   & a global style or stance to maintain; always injected \\
\bottomrule
\end{tabular*}
\caption{The DSL commitment types and their injection policy.}
\label{tab:dsl-schema}
\end{table}
MRCA turns a verifier failure into a repair decision through two static lookups and a bounded computation, with no model call at any stage. Table~\ref{tab:mrca-cost} gives the node-type prior, and Table~\ref{tab:mrca-ref} collects the failure-typing map and the repair-decision map referenced in the framework.

\begin{table}[t]
\centering\small
\begin{tabular*}{\columnwidth}{@{\extracolsep{\fill}}lcc@{}}
\multicolumn{3}{@{}l}{\textbf{Type prior $\lambda(v,\tau)$.} Path~A, Layer~4.}\\
\toprule
Node type & \textsc{consistency} & \textsc{scope} \\
\midrule
\textsc{intent} (planning) & $0.8$ & $1.5$ \\
\textsc{content}           & $1.5$ & $0.8$ \\
\textsc{dsl-claim}         & $1.3$ & $1.0$ \\
\bottomrule
\end{tabular*}
\caption{The MRCA node-type prior.}
\label{tab:mrca-cost}
\end{table}

\begin{table*}[t]
\centering\small
\begin{tabular*}{\textwidth}{@{\extracolsep{\fill}}lllp{5.6cm}@{}}
\multicolumn{4}{@{}l}{\textbf{(a) Failure typing.} The verifier stamps each failure when a check fires; MRCA infers nothing.}\\
\toprule
Fired check & $\tau$ & Failure class & Captured field \\
\midrule
required topic not covered              & \textsc{content-gap} & \textsc{absence}  & obligation $\leftarrow$ the required topic \\
DSL commitment or claim contradicted    & \textsc{consistency} & \textsc{presence} & chunks $\leftarrow$ NLI window; entry $\leftarrow$ DSL text \\
discourse policy violated               & \textsc{scope}       & \textsc{presence} & chunks $\leftarrow$ NLI window \\
unresolved issue closed incorrectly     & \textsc{consistency} & \textsc{presence} & chunks $\leftarrow$ NLI window \\
required step for an open issue missing & \textsc{content-gap} & \textsc{absence}  & obligation $\leftarrow$ the DSL entry \\
\bottomrule
\end{tabular*}

\smallskip
\begin{tabular*}{\textwidth}{@{\extracolsep{\fill}}cp{10.1cm}@{}}
\multicolumn{2}{@{}l}{\textbf{(b) Repair decision.} Both attribution paths converge on one of three actions.}\\
\toprule
Decision & Trigger $\rightarrow$ action \\
\midrule
\textsc{current-local}   & fault in the current section $\rightarrow$ rewrite it; history untouched \\
\textsc{historical-isolated}   & fault in an earlier section, not propagated $\rightarrow$ fix that section, re-run the current one \\
\textsc{historical-contagious} & fault has spread through intervening sections $\rightarrow$ roll back and regenerate from the responsible section \\
\bottomrule
\end{tabular*}

\caption{The MRCA static maps.}
\label{tab:mrca-ref}
\end{table*}

\paragraph{Contagion signals.}
Section~\ref{ssec:corr} sizes a historical repair by how far the responsible section's error has spread. Let $r$ be the responsible section, $k=\mathrm{section}(r)$, $t=\mathrm{section}(s_f)$, and $J=\{j:k<j<t\}$ the sections written between them; an empty $J$ returns \textsc{historical-isolated}. For each intervening section $s_j$ MRCA reads three judge-free reach channels from the shared graph,
\begin{align}
P_j &= \rho(r\to s_j), \\
D_j &= \frac{|\{e\in\mathrm{DSL}(s_j):\mathrm{prov}(e)=r\}|}{|\mathrm{DSL}(s_j)|+\varepsilon}, \\
S_j &= \max_{h\in H}\cos\!\big(E(h),E(s_j)\big),
\end{align}
where the graph reach $P_j$ reuses the Layer-3 reachability, the ledger reach $D_j$ is the share of $s_j$'s injected commitments whose provenance is $r$, and the content reach $S_j$ is the strongest embedding match between the failing claims $H$ and $s_j$. A noisy-OR fuses the three channels, so $s_j$ is reached if the error can arrive through any of them,
\begin{equation}
U_j = 1-(1-P_j)(1-D_j)(1-S_j).
\end{equation}
Two further signals weight each section by how fragile and how symptomatic it is,
\begin{align}
Q_j &= \mathrm{clip}\!\Big(\tfrac{\theta_{\mathrm{safe}}-\mathrm{score}_j}{\theta_{\mathrm{safe}}-\theta_{\mathrm{pass}}},\,0,\,1\Big), \\
M_j &= \cos\!\big(E(\mathrm{feedback}_j),E(d_F)\big),
\end{align}
where the quality pressure $Q_j$ rises as $s_j$ sits nearer its passing threshold than its safe line, and the failure echo $M_j$ is high when $s_j$'s own validator warning rhymes with the current failure descriptor $d_F$. The contagion score averages the product over $J$, and a section counts as contaminated when its reach and pressure both clear a threshold,
\begin{align}
C(r) &= \frac{1}{|J|}\sum_{j\in J}U_j\,Q_j\,M_j, \\
N &= \big|\{j\in J:U_j>\theta_U,\ Q_j>\theta_Q\}\big|.
\end{align}
The fault is \textsc{historical-contagious} when $C(r)\ge\theta_C$ or $N\ge m$, and \textsc{historical-isolated} otherwise, with $\theta_U{=}0.25$, $\theta_Q{=}0.35$, $\theta_C{=}0.30$, $m{=}2$, $\theta_{\mathrm{safe}}{=}0.75$, and $\theta_{\mathrm{pass}}{=}0.55$. When DSL provenance is unavailable $D_j{=}0$ and the test falls back to $P_j$ and $S_j$. On the absence path $H$ is the missing obligation and $S_j$ uses $1-\cos$ to detect the same gap in $s_j$. The competence gate that governs whether MetaGating attempts a historical rollback opens only when the diagnosis accuracy recorded for that error tier is at least $0.4$.

\begin{table*}[t]
\centering\small
\setlength{\tabcolsep}{4pt}
\begin{tabular*}{\textwidth}{@{\extracolsep{\fill}}ll c cc c cccc}
\toprule
 & & & \multicolumn{2}{c}{Content} & Structure & \multicolumn{4}{c}{Citation} \\
\cmidrule(lr){4-5}\cmidrule(lr){7-10}
Backbone & System & Ov$\uparrow$ & ER$\uparrow$ & Cov$\uparrow$ & LA$\uparrow$ & CD$\uparrow$ & SD$\uparrow$ & SB$\uparrow$ & CQ$\uparrow$ \\
\midrule
\multirow{3}{*}{GLM-5.1}
 & AutoSurvey   & $0.7416$ & $0.5494$ & $0.7750$ & $0.5613$ & $0.7672$ & $0.7900$ & $0.9548$ & $0.7935$ \\
 & SurveyForge  & $0.5298$ & $0.4897$ & $0.5470$ & $0.8991$ & $0.3259$ & $0.5012$ & $0.9290$ & $0.0166$ \\
 & \textbf{MetaWriter (ours)} & $\mathbf{0.7866}$ & $0.7006$ & $0.8667$ & $0.8315$ & $0.5591$ & $0.8188$ & $0.9737$ & $0.7561$ \\
\midrule
\multirow{3}{*}{DeepSeek-V4-Flash}
 & AutoSurvey   & $0.6753$ & $0.5724$ & $0.8770$ & $0.3790$ & $0.6288$ & $0.7427$ & $0.9704$ & $0.5571$ \\
 & SurveyForge  & $0.5134$ & $0.5135$ & $0.8733$ & $0.8538$ & $0.0107$ & $0.4133$ & $0.9158$ & $0.0135$ \\
 & \textbf{MetaWriter (ours)}              & $\mathbf{0.8266}$ & $0.6880$ & $0.8020$ & $0.8917$ & $0.9718$ & $0.8515$ & $0.9535$ & $0.6276$ \\
\midrule
\multirow{3}{*}{GPT-5.4}
 & AutoSurvey   & $0.5675$ & $0.7412$ & $0.7500$ & $0.0829$ & $0.8870$ & $0.3633$ & $0.9658$ & $0.1822$ \\
 & SurveyForge  & $0.5961$ & $0.5290$ & $0.8396$ & $0.2877$ & $0.9425$ & $0.5002$ & $0.9652$ & $0.1083$ \\
 & \textbf{MetaWriter (ours)}              & $\mathbf{0.8004}$ & $0.6700$ & $0.8400$ & $0.6161$ & $0.9956$ & $0.8030$ & $0.9573$ & $0.7210$ \\
\bottomrule
\end{tabular*}
\caption{Per-backbone main comparison on MetaBench.}
\label{tab:main-full}
\end{table*}

\begin{algorithm}[t]
\caption{A process report for one MetaBench survey.}
\label{alg:report}
\small
\textbf{Survey}: Vaccination and myasthenia gravis (MetaBench, medical)\\
\textbf{Trace}: 6 sections, 21 references; targeted review about 6 vs 22 minutes
\begin{algorithmic}
\STATE \textbf{[0] Review budget} \textit{(rank by content risk $\times$ uncertainty)}
\STATE \quad \textsc{high} association vs causation across the paper $\Rightarrow$ block [2]
\STATE \quad \textsc{med} mechanism carried over from animal models $\Rightarrow$ block [3]
\STATE \textbf{[1] Self-correction} at S2 \textit{(softened an overreaching claim)}
\STATE \quad before: ``autoimmune responses in myasthenia gravis; mimicry with ACh receptors''
\STATE \quad after: ``in susceptible individuals; homology with self-proteins at the NMJ''
\STATE \quad \textbf{action}: judge whether the generalization stays faithful to the evidence
\STATE \textbf{[2] Uncertainty} at whole text \textit{(claim validity)}
\STATE \quad the evidence is observational, so it supports association, not causation
\STATE \quad \textbf{action}: read once and check every causal verb
\STATE \textbf{[3] Assumption} at S2 \textit{(evidence transfer)}
\STATE \quad assumes molecular mimicry seen in animal models explains human MG
\STATE \quad \textbf{action}: confirm the transfer is adequately hedged
\STATE \textbf{[4] Lessons} \textit{(self-diagnosis)}
\STATE \quad least reliable on this topic at the association vs causation boundary
\STATE \textbf{[5] Caveats}
\STATE \quad the uncertainty values are self-reported and uncalibrated, treat as relative only
\end{algorithmic}
\end{algorithm}

\section{Process Report Example}\label{app:report}
Report~\ref{alg:report} is a schematic instance of the process report described in Section~\ref{sec:framework}, emitted alongside a MetaBench survey on vaccination and myasthenia gravis. It shows the six blocks in the order a reviewer reads them.

Block [0] is the review budget. It ranks the open issues by content risk times uncertainty, so a reviewer with limited time knows which block to open first. Blocks [1] through [3] are the issues themselves. Each names the failure, locates it at a section or at the whole text, and states one concrete review action, so the reviewer is given a task rather than a warning. Block [1] records a repair MetaWriter already made and asks the reviewer to judge whether the softened claim stays faithful to the evidence, which is the case where the system is least able to check itself. Block [4] is the system's own diagnosis of where it is least reliable on this topic. Block [5] states the caveats, of which the important one is that the uncertainty values are self-reported and uncalibrated, so they order the issues but do not measure them.

The report is what makes the targeted review in Table~\ref{tab:human} possible. Every entry is derived from the attribution graph and the recorded generation-time confidence, so no entry is produced by asking a model to review the finished text.

\section{Per-Backbone Main Comparison}\label{app:main-full}
Table~\ref{tab:main-full} reports the full per-backbone breakdown behind the averaged comparison of Table~\ref{tab:main}. Each block fixes one backbone, GLM-5.1, DeepSeek-V4-Flash, or GPT-5.4, and lists the three systems on the same seven reported metrics, so a system's standing is read within a block rather than through the average. We keep the breakdown here because the body needs only the averaged ranking, while this per-backbone view is what shows the ranking is not an artifact of averaging. MetaWriter keeps the highest overall score on every backbone, which is the evidence that its gain is not tied to a single model family. Single metrics do change hands. On GLM-5.1, for example, SurveyForge has the higher length adherence and AutoSurvey the higher citation density. Reading down a metric column within a block also exposes where each system is strong or weak on a given backbone, information the average hides.

\section{MetaBench Metric Details}\label{app:metrics}
All seven signals clip to $[0,1]$, and body words and body citations both exclude the reference list. Table~\ref{tab:metabench-metrics} names them by dimension; here we give each scoring rule and the two judge rubrics.

\paragraph{Content.}
\emph{Article entity recall} checks whether the draft $y$ keeps the biomedical concepts that make the task distinct, over the task entity set $E_t$ drawn from the source review's topics and article metadata,
\[
\mathrm{ER}=\frac{|\{e\in E_t:\ e\in y\}|}{|E_t|}.
\]
\emph{Coverage score} is judge-based. For each proxy question the judge returns a rubric score $r\in\{1,\dots,5\}$, where $5$ covers key and peripheral aspects, $3$ the core topic with important omissions, and $1$ only minimal coverage. The signal averages the normalized score over the question set $Q$,
\[
\mathrm{Cov}=\frac{1}{|Q|}\sum_{q\in Q}\frac{r_q-1}{4}.
\]

\paragraph{Structure.}
\emph{Length adherence} scores a body of $W$ words against the requested budget $B$ rather than the source length, with full credit at target and a symmetric penalty for being too short or too long,
\[
\mathrm{LA}=\min\!\big(W/B,\ B/W\big).
\]

\paragraph{Citation.}
\emph{Citation count/density} maps the body citation count $C$ to a density and interpolates between an inner no-penalty band and an outer failure band (Appendix~\ref{app:validity}),
\[
d=1000\,C/W.
\]
\emph{Section distribution} assigns each citation to one of six review slots and compares each slot share $q_s=C_s/C$ against a six-slot prior, with a per-slot penalty $\ell_s$,
\[
\mathrm{SD}=1-\sum_{s}p_s\,\ell_s(q_s).
\]
\emph{Source balance} penalises concentration through the top single-source share $\mu$, mapped between a tolerated and a hard-fail threshold,
\[
\mu=\max_j C_j/C.
\]
\emph{Citation quality F1} is the second judge-based signal. Per citation the judge decides whether the cited excerpt supports the claim and whether the citation is necessary rather than merely topically adjacent. Precision $P$ is the fraction of necessary citations, recall $R$ the fraction of claims backed by at least one cited source, and $R$ is scaled by $1-e^{-0.01N}$ for $N$ claims before combining,
\[
\mathrm{F1}=\frac{2PR}{P+R}.
\]

\paragraph{Judge protocol and NA handling.}
Both judges run at temperature $0$ behind a fixed JSON schema, and their raw returns are logged in the per-run diagnostics separately from the deterministic signals. Every signal is scored on every task. When a signal's input is undefined because the system failed to produce it, the signal scores $0$ rather than being dropped, so a draft with no citation manifest scores $0$ on citation quality F1 and a draft with too few body citations scores $0$ on section distribution. Withholding an output is a capability failure and is priced as one, which leaves no way to raise a score by producing less. A task's overall score Ov is the unweighted mean of the seven signals.

\section{Human Review Metrics}\label{app:human-metrics}
Write $D$ for the surveys a reviewer $r$ reads and $E_d=F_d\sqcup H_d$ for the error catalog of survey $d$, where $F_d$ holds the errors the process report surfaces and $H_d$ those it does not. Let $R_{r,d}$ be the items $r$ submits on $d$. A blind adjudicator rules each submitted item \textsc{matched}, \textsc{valid-unlisted}, or \textsc{false}, and $M_{r,d}$ collects the catalog errors its \textsc{matched} items identify. An error found twice by the same reviewer on the same survey counts once.
\begin{gather*}
\mathrm{Rec_{all}}(r)=\frac{\sum_{d}|M_{r,d}|}{\sum_{d}|E_d|}
\quad
\mathrm{Rec_{held}}(r)=\frac{\sum_{d}|M_{r,d}\cap H_d|}{\sum_{d}|H_d|},\\
\mathrm{FA}(r)=\frac{\sum_{d}\sum_{c\in R_{r,d}}\mathbf{1}\!\left[\mathrm{verdict}(c)=\textsc{false}\right]}{\sum_{d}|R_{r,d}|},\\
\mathrm{Time}(r)=\frac{1}{|D|}\sum_{d}\Delta_d.
\end{gather*}
where $\Delta_d$ is elapsed time on $d$ in minutes, net of pauses. The FA denominator is what the reviewer submitted rather than the catalog, so a \textsc{valid-unlisted} item stays in the denominator and enters no numerator. Both groups are scored against the same $F_d$ and $H_d$ partition, which carries no operational meaning for the group without the report but is the only basis on which the two are comparable.

Each quantity is computed per reviewer and then averaged over the ten members of a group, so each group contributes ten values rather than one pooled ratio. We compare the groups with a two-sided Mann-Whitney U test, report Cliff's $\delta$ as the effect size, and apply a Holm-Bonferroni correction across the four quantities.

\section{MetaBench Threshold Calibration}\label{app:validity}
Every band and prior in the citation dimension is estimated from human reviews rather than hand-set, so a draft is scored against how experts actually cite. Citation count/density takes its inner no-penalty band and outer failure band from the body-citation density $d=1000\,C/W$ measured over a $300$-review corpus, and source balance takes its tolerated and hard-fail single-source shares from the same corpus. Section distribution estimates its six-slot prior and per-slot no-penalty intervals from the $272$ reviews whose citations map cleanly onto the six slots, covering $12{,}298$ body citation mentions. Each metric interpolates linearly between its inner and outer band, so a draft near expert behaviour scores near $1$ and degrades smoothly as it drifts. These bands are medical-domain statistics and stay fixed across all backbones and tasks.

\end{document}